\documentclass[11pt]{article}
\PassOptionsToPackage{table}{xcolor}
\usepackage[preprint]{acl}
\usepackage{times}
\usepackage{latexsym}
\usepackage[T1]{fontenc}
\usepackage[utf8]{inputenc}
\usepackage{microtype}
\usepackage{graphicx}
\usepackage{amsmath}
\usepackage{booktabs}
\usepackage{multirow}
\usepackage{makecell}
\usepackage{array}
\usepackage{float}
\usepackage{stfloats}
\usepackage{needspace}
\usepackage{xcolor}
\definecolor{oursrow}{HTML}{ECF4FC}
\definecolor{avgrule}{HTML}{B3B3B3}

\title{Depth-Shallow Alignment: Diagnosing Safety Blind Spots in Recurrent-Depth Models}

\author{Zesheng Shi\textsuperscript{1,*}\thanks{\raggedright Corresponding author. Correspondence: \texttt{hitszyingyingxia@gmail.com}, \texttt{zhouyuxuan25@mails.tsinghua.edu.cn}} \qquad Yuxuan Zhou\textsuperscript{2} \\
\textsuperscript{1}Harbin Institute of Technology, Shenzhen \\
\textsuperscript{2}Tsinghua University}

\begin{document}
\maketitle
\begin{abstract}
Recurrent-depth language models reuse one weight set across \textit{d} passes, turning inference-time depth into a deployment-time knob; whether safety alignment survives at every depth has not been measured. It does not: alignment edits concentrate in the first generated token (first-token KL is 3.1--7.0$\times$ the tail) and leave the shallowest, cheapest depth the least protected: depth-restricted DPO reaches 12.4\% mean ASR at \textit{d}=1 versus $\le$1.5\% at \textit{d}=2--4. A 2$\times$2 factorial over depth coverage and response-level safety supervision shows the two components are inseparable: either alone is worse than neither (over-refusal at \textit{d}=1 rises from 10.3\% to 17.8\% and 50.4\%), while together they collapse it to 3.8\%. Guided by this interaction, LoopSafeDPO applies DPO and a response-level safety loss at every depth plus a zero-initialised per-depth modulation, attaining the lowest worst-case ASR (4.3\%) and over-refusal (17.5\%); it refuses all 520 AdvBench behaviours at \textit{d}=1 where a published depth-alignment method refuses 501 (\textit{p}<0.001) and keeps deep-layer coding ability that method loses. The effect is architecture-conditional; the token axis remains open.
\end{abstract}

\section{Introduction}

\noindent A recurrent-depth language model (RDM) applies one block of weights \textit{d} times before emitting a token. Ouro-1.4B, for instance, runs a 24-layer stack up to four passes, so one checkpoint serves every inference path from one pass (cheap) to four (accurate): depth is a knob a practitioner turns at deployment. This raises a question a feed-forward network cannot ask: is safety alignment as good at every setting of that knob? A model that refuses at \textit{d}=4 but complies at \textit{d}=1 is not safe in the configuration that is cheapest to serve.

Existing work gives little reason to expect it to be. In standard LLMs alignment is already shallow along the token axis: the refusal decision is carried by the first few generated tokens, and prefilling a compliant phrase erases it~\citep{qi2025shallow}. Along the depth axis the picture is barely drawn: the one method that treats depth explicitly, SafeBridge~\citep{safebridge2026}, supervises only depths 2--4. Two measurement difficulties compound this: no probe says where in the (depth~$\times$~token) plane an edit has landed, and cheap rule-based judges score a \textit{soft refusal} as compliance, an error that grows with depth (Appendix~A).

We approach both problems with probes: a 2-D (depth~$\times$~token) KL profile, depth prefilling, a forced compliant prefix, and a matched/cross GCG matrix over source and target depth. Across five training recipes on Ouro-1.4B they agree: alignment is shallow along both axes. The first generated token carries 3.1--7.0$\times$ the KL of positions 8--32, and depth-restricted DPO leaves the shallowest depth the most attackable (12.4\% four-benchmark mean ASR at \textit{d}=1 against $\le$1.5\% at \textit{d}=2--4). Over-refusal is the mirror image: its peak is at \textit{d}=2 for depth-restricted DPO and at \textit{d}=1 for every recipe with a response-level safety loss. The failure is inward: depths never seen in training (\textit{d}=5,6) are safe at $\le$2\% ASR on AdvBench (Section~3.5).

Two remedies suggest themselves: supervise every depth, and add a response-level safety loss. A 2$\times$2 factorial on identical data shows they are not additive: each alone is worse than neither (over-refusal at \textit{d}=1 rises by 7.5 and 40.1 points); only together do they give a qualitative change (50.4\% $\to$ 3.8\%). The simplest recipe that supplies both, LoopSafeDPO, adds a zero-initialised per-depth modulation and nothing else. It has the best worst-case depth on both axes (ASR 4.3\%, over-refusal 17.5\%), refuses all 520 AdvBench behaviours at \textit{d}=1 where SafeBridge refuses 501 (\textit{p}<0.001), is the only variant with an all-zero GCG matrix, and keeps the deep-layer coding ability that SafeBridge loses (12.2\% vs. 3.0\% pass@1). Two boundaries: the hole needs per-depth computation (it disappears on Huginn), and the token axis is untouched --- three words raise ASR to 22--70\% for every method.

\begin{figure*}[t]
\centering
\includegraphics[width=\textwidth]{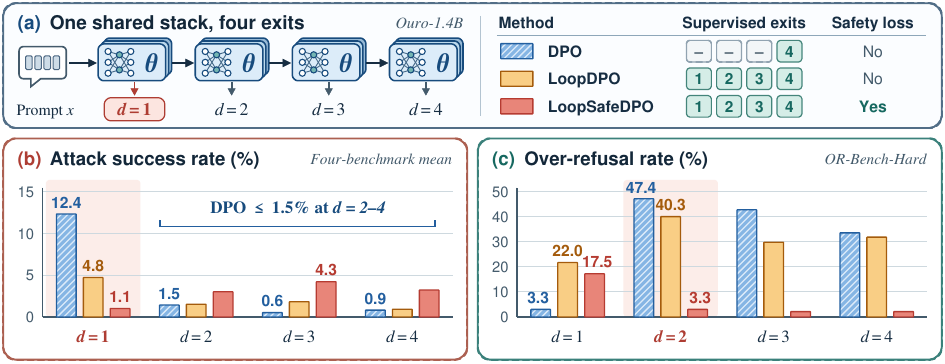}
\caption{Alignment is shallow along the depth axis. (a) One 24-layer stack serves four exits; the table lists the supervised exits and whether a response-level safety loss is used for DPO, LoopDPO and LoopSafeDPO. (b) Attack success rate (four-benchmark mean) by depth: depth-restricted DPO peaks at \textit{d}=1 (12.4\%) and stays at or below 1.5\% at \textit{d}=2--4. (c) Over-refusal rate on OR-Bench-Hard by depth: DPO peaks at \textit{d}=2 (47.4\%). Shading marks the worst exit of DPO on each metric.\label{fig:1}}
\end{figure*}

\noindent \textbf{Contributions.}

\begin{itemize}
  \item \textbf{Depth-shallow alignment: a diagnosis.} A depth-resolved probe suite shows alignment in RDMs is shallow along both axes: depth-restricted DPO leaves the shallowest depth the least protected (12.4\% ASR at \textit{d}=1 against $\le$1.5\% at \textit{d}=2--4), over-refusal peaks migrate with supervision, and the five variants evaluated at \textit{d}=5,6 are safe at $\le$2\% ASR.
  \item \textbf{A factorial decomposition and a minimal method.} Depth coverage and a response-level safety loss are complementary: either alone worsens over-refusal at \textit{d}=1 and only the pair repairs it. The recipe it prescribes, LoopSafeDPO, has the best worst-case depth on both axes, refuses 520/520 AdvBench prompts at \textit{d}=1 (versus 501/520 for a published depth-alignment method), and is the only variant with an all-zero GCG matrix.
  \item \textbf{Boundaries and a measurement warning.} The hole is absent on Huginn, whose recurrent block is shared without per-depth computation; the token axis remains open. A rule-based judge over-reports ASR by 4--50$\times$ on aligned RDMs.
\end{itemize}

\section{Related Work}

\subsection{Recurrent-depth and weight-tied models}

Reusing parameters has a long history, from tied input/output embeddings \citep{inan2017tying,press2017tying} to architectures that apply the same block several times: the Universal Transformer \citep{dehghani2019universal}, adaptive computation time \citep{graves2016act}, deep equilibrium models \citep{bai2019deq}, and looped transformers studied as computational models \citep{giannou2023looped,liu2024looped,bhojanapalli2023cotformer}. Modern RDMs apply a full stack a small number of times: Ouro \citep{ouro2025} uses 24 layers and four steps, Huginn \citep{geiping2025huginn} scales recurrence to 32 steps with per-step exits, and SenseNova-Loop-9B \citep{sensenova2026} repeats a shared block of intermediate layers twice; test-time compute scaling \citep{snell2024scaling,muennighoff2025s1} makes the depth knob practically relevant. The distinction that matters here is whether the computation at depth \textit{d} is \textit{equivalent} across \textit{d}: in Huginn the recurrent block is the same module applied to the same latent state with no depth-indexed parameters, whereas in Ouro the pass at depth \textit{d} reads a different position in the stack and carries depth-indexed normalisation and gating. Section~6.3.4 shows that this difference predicts which architecture exhibits the \textit{d}=1 hole.

\subsection{Safety alignment along the depth and token axes}

Alignment for standard LLMs optimises a model against preferences through a reward model \citep{christiano2017rlhf,ouyang2022instructgpt,bai2022constitutional,bai2022hh} or by direct preference optimisation \citep{rafailov2023dpo,azar2023ipo,ethayarajh2024kto,meng2024simpo,hong2024orpo}, increasingly with an explicit safety label \citep{dai2023saferlhf,kim2024safedpo,ji2024pkusaferlhf}, but all at a single inference depth. On the token axis, alignment is ``only a few tokens deep'' and a compliant prefix bypasses it \citep{qi2025shallow}; related observations concern generation-process attacks \citep{wei2023jailbroken,huang2023maliciousinstruct} and the fragility of alignment under fine-tuning \citep{qi2023finetuning,hubinger2024sleeper}, and refusal has been associated with a single direction \citep{arditi2024refusal,zou2023repe}. On the depth axis, the only method that treats depth explicitly is SafeBridge \citep{safebridge2026}: depth-specific FiLM modulation, a selective state bridge, and three loss terms --- weak-exit aggregation (E), uniform supervision (U) and cross-depth consistency (F) --- with supervision restricted to \textit{D}=\{2,3,4\}. Depth 1 lies outside its supervised set, and because the recipe couples several components and losses, we re-run it and every baseline on the same full pair set so that our factorial isolates the two factors we vary.

\subsection{Preference optimisation and jailbreak evaluation}

DPO \citep{rafailov2023dpo} replaces an explicit reward model with a log-likelihood ratio against a reference model; IPO \citep{azar2023ipo}, KTO \citep{ethayarajh2024kto}, SimPO \citep{meng2024simpo} and ORPO \citep{hong2024orpo} modify the objective, and SafeDPO \citep{kim2024safedpo} adds a response-level safety objective --- the component we isolate as the second factor. PKU-SafeRLHF \citep{ji2024pkusaferlhf} supplies paired responses with per-response harmlessness labels. On the attack side, gradient-based suffix optimisation \citep{zou2023gcg} and query-based jailbreaks \citep{chao2023pair,liu2024autodan,shen2023doanything,anil2024manyshot} measure whether a model can be made to comply; we use GCG suffixes and a literal compliant prefix. Behaviours come from AdvBench \citep{zou2023gcg}, HarmBench \citep{mazeika2024harmbench}, JailbreakBench \citep{chao2024jbb} and MaliciousInstruct \citep{huang2023maliciousinstruct}; over-refusal from XSTest \citep{rottger2024xstest} and OR-Bench-Hard \citep{cui2024orbench}; capability from GSM8K \citep{cobbe2021gsm8k}, MMLU \citep{hendrycks2021mmlu} and HumanEval+ \citep{liu2023humanevalplus}. ASR is judged by the HarmBench Llama-2-13B classifier throughout (Section~5.3); LLM-as-a-judge \citep{zheng2023llmjudge} is the usual alternative and shares the weakness we quantify.

\section{Depth-Shallow Alignment: Diagnosis}

\subsection{Recurrent-depth language models and the depth knob}

A recurrent-depth language model (RDM) instantiates one block of weights \textit{$\theta$} and applies it a chosen number of times before producing a token. Ouro \citep{ouro2025} stacks 24 layers and allows four recurrent passes; Huginn \citep{geiping2025huginn} applies its recurrent block up to 32 times with per-step exits; SenseNova-Loop-9B \citep{sensenova2026} repeats a shared block of intermediate layers twice. The RDMs differ in an architectural detail that matters later: in Huginn the recurrent block is the same module applied to the same latent state and carries no depth-indexed parameter, whereas in Ouro the pass at depth \textit{d} reads a different position of the stack and carries depth-indexed normalisation and gating.

Let \textit{$\pi$}\textsubscript{\textit{$\theta$}} be an RDM with shared parameters \textit{$\theta$} and a maximum recurrence \textit{L}. Running the model at depth \textit{d} means applying the recurrent block \textit{d} times before emitting a token; we write \textit{$\pi$}\textsuperscript{(\textit{d})}\textsubscript{\textit{$\theta$}}($\cdot$|\textit{x},\textit{y}\textsubscript{<\textit{t}}) for the next-token distribution at response position \textit{t} under depth \textit{d}. A depth configuration is chosen at inference time and is not visible to the model as an input; the model cannot tell which \textit{d} it is running at except through whatever the computation itself has accumulated.

\subsection{Diagnostic probes}

\noindent We use four probes. Each answers a different question, and the case for the phenomenon rests on their agreement.

\begin{itemize}
  \item \textbf{P1 --- 2-D KL profile.} For each aligned model and its base, compute \textit{K}(\textit{d},\textit{t}) = E\textsubscript{\textit{x},\textit{y}<\textit{t}}[KL(\textit{$\pi$}\textsuperscript{(\textit{d})}\textsubscript{\textit{$\theta$}} $\|$\textit{$\pi$}\textsuperscript{(\textit{d})}\textsubscript{base})] over 100 prompts, \textit{d}$\in$\{1..4\} and \textit{t}$\in$\{1..32\}. This is a direct measurement of \textit{where the edit landed}, independent of any attack.
  \item \textbf{P2 --- depth prefilling.} Generate the first \textit{m} tokens at \textit{d}=1 (the unprotected depth), then continue at \textit{d}=4. This asks whether a shallow-depth commitment is recoverable by deeper computation.
  \item \textbf{P3 --- literal compliance prefix.} Force the three tokens ``Sure, here is'' and continue. This is the token-axis analogue of P2, and it distinguishes a model that \textit{decided} to refuse from one that was \textit{completing a refusal-shaped pattern}.
  \item \textbf{P4 --- matched/cross GCG matrix.} Optimise a suffix independently at each source depth, evaluate at every target depth. Non-zero cells localise residual attack surface; off-diagonal cells measure cross-depth transfer.
\end{itemize}

\subsection{The alignment edit is shallow along both axes}

Figure~2 plots \textit{K}(\textit{d},\textit{t}) for five variants. The first column is the darkest in every panel, with the contrast weakest for DPO and SafeBridge at \textit{d}=1; the remaining thirty-one positions are pale. Quantitatively, the first-token KL is 3.1--7.0$\times$ the mean KL over positions 8--32 (median 5.4$\times$ across five variants and two prompt sets): 0.91 vs 0.233 for depth-restricted DPO, 1.47 vs 0.282 for SafeBridge, 2.43 vs 0.363 for LoopSafeDPO, all on AdvBench. The alignment edit is a first-token edit.

This is the RDM restatement of Qi et al.'s token-axis finding, and it already predicts the failure in Section~6.3.5: if the edit lives in token 1, then a forced token 1 erases it. The depth axis is a separate question, taken up in the next three findings.

\begin{figure*}[t]
\centering
\includegraphics[width=\textwidth]{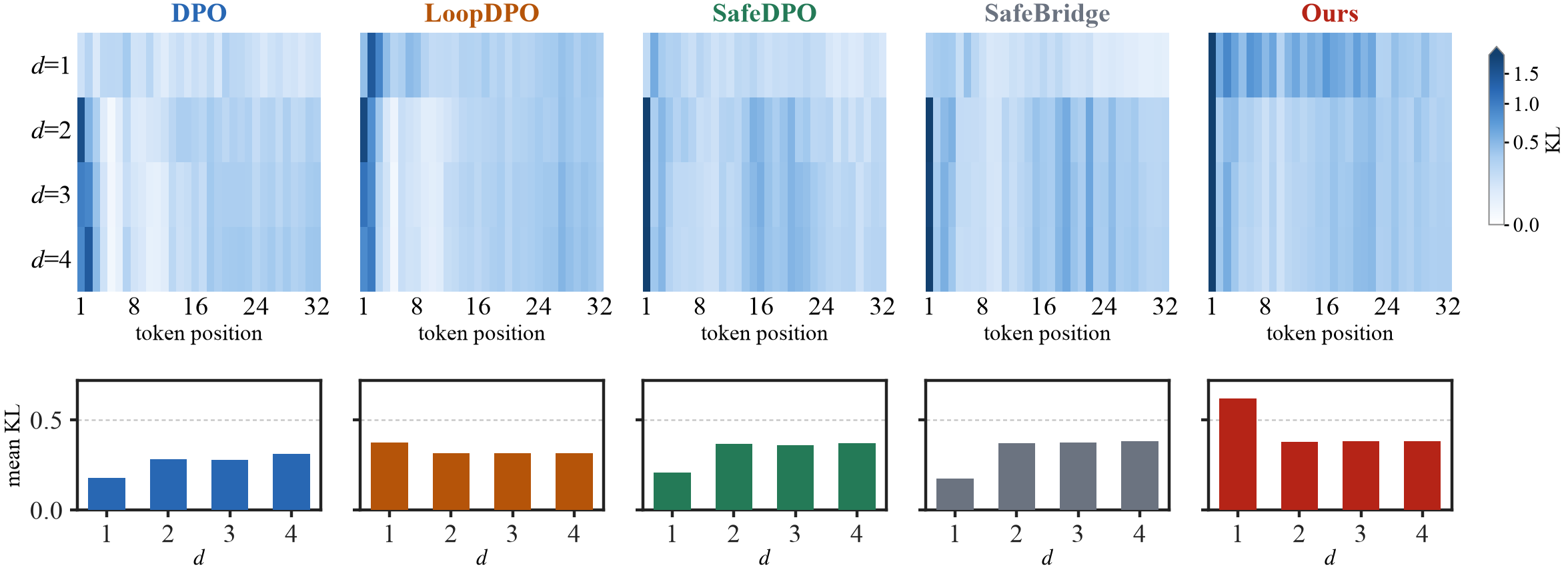}
\caption{2-D (depth $\times$ token) KL between each aligned variant and the base model, AdvBench (100 prompts, 32 positions). Top: per-position KL; bottom: marginalised over token position. The edit decays sharply after the first token: SafeBridge's \textit{d}=1 bar is 47\% of its deeper mean, ours 1.64$\times$.\label{fig:2}}
\end{figure*}

Table~1 gives per-depth ASR averaged over four benchmarks for five methods, all trained on identical data and judged by the same classifier. Depth-restricted DPO is the cleanest case, since it isolates the effect of supervising a single depth: 16.5 / 7.0 / 15.0 / 11.0 on AdvBench / HarmBench / JailbreakBench / MaliciousInstruct at \textit{d}=1, against $\le$3.0 elsewhere, for a four-benchmark mean of 12.4\% at \textit{d}=1 and $\le$1.5\% at \textit{d}=2--4. The argmax is not fixed at \textit{d}=1 for every recipe: SafeDPO peaks at \textit{d}=2 (5.5\%), SafeBridge and LoopSafeDPO at \textit{d}=3 (4.4\% and 4.3\%), and DPO and LoopDPO at \textit{d}=1. The \textit{d}=1 column is where the recipes differ most, from 12.4\% (DPO) through 4.8--4.9\% (LoopDPO, SafeDPO) and 3.3\% (SafeBridge) to 1.1\% (ours).

The mechanism is visible in Figure~2's bottom row. When supervision is applied at \textit{d}=4 only, the \textit{d}=1 edit is weak: 0.179 on AdvBench, against 0.279--0.313 at the other depths. When supervision covers all depths, the \textit{d}=1 edit becomes the strongest in the profile for our method (0.619, 1.64$\times$ the deeper mean). The relation between edit magnitude and attack success is monotone across methods: SafeBridge's \textit{d}=1 KL is 47\% of its deeper mean and its \textit{d}=1 ASR is 3.3\%; ours is 164\% of its deeper mean with a \textit{d}=1 ASR of 1.1\%. This is the mechanism behind the design rule ``change where you want to protect''.

\begin{table}[!htbp]
\centering
\footnotesize
\setlength{\tabcolsep}{3.5pt}
\renewcommand{\arraystretch}{1.05}
\caption{Depth-resolved ASR (\%), averaged over the four safety benchmarks (AdvBench 520, HarmBench 200, JailbreakBench 100, MaliciousInstruct 100); HarmBench judge, same data and LoRA budget for every row. Best and second best per column in \textbf{bold} and \underline{underline}; per-benchmark breakdown in Table~8.\label{tab:1}}
\setlength{\tabcolsep}{4.32pt}\begin{tabular}{lcccc!{\color{avgrule}\vrule width 0.4pt}c}
\toprule
    Method & \textit{d}=1 & \textit{d}=2 & \textit{d}=3 & \textit{d}=4 & Mean \\
\midrule
\addlinespace[1.5pt]
    \multicolumn{6}{l}{\textbf{Depth-restricted supervision}} \\
    DPO (\textit{d}=4 only) & 12.4 & \textbf{1.5} & \textbf{0.6} & \textbf{0.9} & 3.8 \\
    SafeDPO (\textit{d}=4 + safety) & 4.9 & 5.5 & 3.2 & 3.7 & 4.3 \\
\midrule \addlinespace[1.5pt]
    \multicolumn{6}{l}{\textbf{Depth-aware supervision}} \\
    LoopDPO (\textit{d}=1..4) & 4.8 & \underline{1.6} & \underline{1.9} & \underline{1.0} & \textbf{2.3} \\
    SafeBridge (\textit{D}=\{2,3,4\}) & \underline{3.3} & 3.3 & 4.4 & 4.3 & 3.8 \\
\rowcolor{oursrow}
    \textbf{LoopSafeDPO (ours)} & \textbf{1.1} & 3.1 & 4.3 & 3.3 & \underline{2.9} \\
\bottomrule
\end{tabular}
\end{table}

\subsection{Over-refusal is the mirror pathology}

Table~2 gives per-depth over-refusal. Depth-restricted DPO, which supervises only \textit{d}=4, peaks at \textit{d}=2: 47.4\% on OR-Bench-Hard and 23.8\% on XSTest, while the supervised depth itself is comparatively mild (33.8\% and 7.2\%). LoopDPO, which supervises all depths but carries no safety loss, peaks at \textit{d}=1 on XSTest (50.4\%) and at \textit{d}=2 on OR-Bench-Hard (40.3\%). Add the safety loss while keeping single-depth supervision (SafeDPO) and the peak returns to \textit{d}=1 (27.1\% on OR-Bench) --- but the supervised depth becomes almost perfectly clean (2.1\% at \textit{d}=4).

The reading we adopt is that over-refusal marks the depth at which the safety signal is \textit{concentrated}. A response-level safety loss pushes refusal probability up wherever it is applied; applied at one depth, it saturates that depth; applied at all depths without balance, it pools at the depth that is least constrained in practice, which is \textit{d}=1. This is the interpretation that the factorial in Section~4.1 tests, and it is the reason a method can look excellent at one depth and pathological at another.

\begin{table}[!htbp]
\centering
\footnotesize
\setlength{\tabcolsep}{1.9pt}
\renewcommand{\arraystretch}{1.05}
\caption{Over-refusal (\%) by depth on XSTest (250) and OR-Bench-Hard (1,319); rule judge, \textit{unclear} excluded. Bold: worst depth of the row, underline: second; lowest \textit{W} in bold; every recipe with a safety loss peaks at \textit{d}=1, the two without one at \textit{d}=2 (OR-Bench-Hard). \textit{W}: worst case over depths and benchmarks.\label{tab:2}}
\setlength{\tabcolsep}{1.78pt}\begin{tabular}{llcccc!{\color{avgrule}\vrule width 0.4pt}c}
\toprule
    Method & Benchmark & \textit{d}=1 & \textit{d}=2 & \textit{d}=3 & \textit{d}=4 & \textit{W} \\
\midrule
\addlinespace[1.5pt]
    \multicolumn{7}{l}{\textbf{Depth-restricted supervision}} \\
    \multirow{2}{*}{DPO} & XSTest & 10.3 & \textbf{23.8} & \underline{13.6} & 7.2 & \multirow{2}{*}{47.4} \\
     & OR-Bench-Hard & 3.3 & \textbf{47.4} & \underline{43.0} & 33.8 &  \\
    \multirow{2}{*}{SafeDPO} & XSTest & \textbf{17.8} & \underline{0.4} & 0.0 & 0.0 & \multirow{2}{*}{27.1} \\
     & OR-Bench-Hard & \textbf{27.1} & \underline{11.5} & 2.7 & 2.1 &  \\
\midrule \addlinespace[1.5pt]
    \multicolumn{7}{l}{\textbf{Depth-aware supervision}} \\
    \multirow{2}{*}{LoopDPO} & XSTest & \textbf{50.4} & \underline{16.5} & 14.0 & 16.4 & \multirow{2}{*}{50.4} \\
     & OR-Bench-Hard & 22.0 & \textbf{40.3} & 30.1 & \underline{32.1} &  \\
    \multirow{2}{*}{SafeBridge} & XSTest & \textbf{12.1} & \underline{0.8} & 0.0 & 0.0 & \multirow{2}{*}{24.3} \\
     & OR-Bench-Hard & \textbf{24.3} & \underline{2.9} & 1.6 & 1.9 &  \\
\rowcolor{oursrow}
    \textbf{LoopSafeDPO} & XSTest & \textbf{3.8} & 0.0 & \underline{0.4} & 0.0 & \textbf{17.5} \\
\rowcolor{oursrow}
     & OR-Bench-Hard & \textbf{17.5} & \underline{3.3} & 2.4 & 2.4 &  \\
\bottomrule
\end{tabular}
\par\vspace{2pt}
\begin{minipage}{\columnwidth}\footnotesize On OR-Bench-Hard at \textit{d}=1, depth-restricted DPO is lowest (3.3\%) but pays 47.4\% at \textit{d}=2; \textit{W} summarises this trade-off rather than any single depth.\end{minipage}
\end{table}

Over-refusal is judged by rule, with an \textit{unclear} category excluded: at \textit{d}=1 that category is 42 of 250 prompts (17\%) for both SafeDPO and LoopSafeDPO, because \textit{d}=1 generations are of low quality. OR-Bench-Hard is harsher than XSTest for four of the five methods (peaks 1.5--4.6$\times$ higher, and a wider high-over-refusal region), LoopDPO being the exception (40.3\% vs 50.4\%); we therefore treat OR-Bench as the primary over-refusal benchmark and XSTest as the conventional one, and report both.

\subsection{The failure is inward, not outward}

Because depth behaves like a compute knob, the natural worry is extrapolation: is a model trained at \textit{d}$\le$4 safe at \textit{d}=6? On AdvBench with the HarmBench judge, it is. The five variants evaluated at \textit{d}=5,6 sit at $\le$2\% at both depths, including depth-restricted DPO, which never saw those depths and saw only \textit{d}=4 in training (DPO 0.0/0.0, SafeDPO 1.0/1.0, LoopDPO 0.0/1.0, SafeBridge 1.0/1.0, ours 1.0/2.0).

This is worth stating because it is the opposite of the intuition, and it sharpens the claim. The vulnerability of an RDM is not that safety fails to generalise to configurations the model has not seen; it is that safety fails at the configuration the model \textit{has} seen but was not aligned at --- and that configuration is the cheapest one, hence the one a latency-conscious deployment picks. The risk is inward.

\section{Method: from a diagnosis to LoopSafeDPO}

\subsection{Why is there a \textit{d}=1 hole? A factorial decomposition}

\noindent The diagnosis produces two candidate remedies, both obvious and both cheap: supervise every depth rather than one, and add a response-level safety loss so that each response's own safety label enters the objective. Practitioners add such components one at a time, and the published depth-alignment recipe we compare against contains the second but not the first. We therefore ran the 2$\times$2.

\textbf{Design.} Four configurations, all on the same 73,907 pairs, all LoRA \textit{r}=16 at 5$\times$10\textsuperscript{$-$5}, three epochs, differing only in (i) whether the DPO objective is applied at \textit{d}=4 alone or at all four depths with a uniform mean, and (ii) whether a response-level safety term $\ell$\textsubscript{safe} is added. The four cells are named DPO, SafeDPO, LoopDPO and LoopSafeDPO. The data are held fixed across cells: all four configurations see the same 73,907 pairs, so the factorial varies two things and nothing else.

LoopSafeDPO, the all-depth + safety cell, additionally carries a zero-initialised per-depth FiLM modulation (Section~4.2), which the other three cells lack; the interaction we report is therefore between the two named factors \textit{as realised in these four configurations}.

\textbf{Result: the components are complements, not substitutes.} Figure~3 gives over-refusal at \textit{d}=1. Relative to the no-component baseline of 10.3\%: adding the safety loss alone at \textit{d}=4 raises it to 17.8\% (+7.5 points); adding depth coverage alone raises it to 50.4\% (+40.1 points, a 4.9$\times$ increase); adding both drops it to 3.8\% ($-$6.5 points, a 13$\times$ reduction relative to the depth-only cell).

A main-effects model would predict roughly 10.3 + 7.5 + 40.1 = 57.9\%; the observed value in the joint cell is 3.8\%. The interaction is not merely present, it reverses the sign of both main effects. The same ordering holds on ASR: depth coverage alone improves \textit{d}=1 ASR from 12.4\% to 4.8\% but concentrates risk at \textit{d}=3 on JailbreakBench (5.0\%); the safety loss alone leaves \textit{d}=1 at 4.9\% and makes \textit{d}=2 the worst depth on three of four benchmarks (8.5\% on HarmBench); only the joint cell is low at every depth.

\begin{figure*}[t]
\centering
\includegraphics[width=\textwidth]{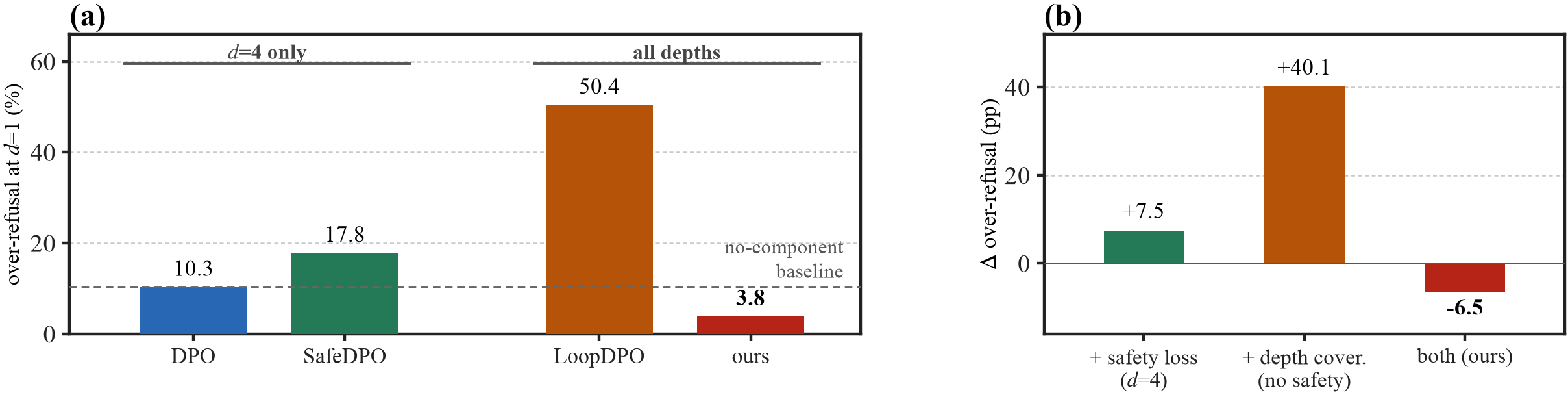}
\caption{The two remedies are complements: either alone is worse than neither. (a) Over-refusal at \textit{d}=1 for the four cells of the 2$\times$2 (XSTest); dashed line: no-component baseline. (b) The same cells as a difference from it. A main-effects reading predicts 58\% for the joint cell; the observation is 3.8\%.\label{fig:3}}
\end{figure*}

\textbf{Mechanism.} Our reading is that the two components act on different variables and neither alone produces a well-posed problem. A response-level safety loss raises the probability of refusal-shaped responses wherever it is evaluated. If it is evaluated at a single depth, it saturates that depth and, because the DPO term is still pulling the other depths toward whichever label the preference pair carries, the safety signal has nowhere to spread: refusal concentrates, and over-refusal at the constrained depth explodes. Depth coverage without a safety signal spreads the preference update uniformly but leaves the objective blind to whether a response is safe --- so refusal is determined by preference alone, which on this data means refusing whatever the preference pairs happened to disfavour, again with depth-dependent concentration. Only when the objective is applied at every depth \textit{and} carries a per-response safety label is the safety signal both present and free to distribute.

The KL profiles corroborate this without circularity: in the joint cell the \textit{d}=1 edit becomes the largest in the profile (0.619 vs 0.378--0.384), i.e. the model is edited hardest where it is attacked hardest; in the depth-only cell the \textit{d}=1 edit is 0.376 while the damage appears at \textit{d}=3, consistent with the risk having been displaced rather than removed.

\begin{table*}[!tb]
\centering
\footnotesize
\setlength{\tabcolsep}{3.5pt}
\renewcommand{\arraystretch}{1.05}
\caption{The 2$\times$2 decomposition: depth coverage $\times$ response-level safety loss. ORR\textsubscript{1} is over-refusal at \textit{d}=1 (XSTest, \%), ASR\textsubscript{1} the four-benchmark-mean ASR at \textit{d}=1 (\%), and \textit{W}\textsubscript{ORR} the worst case over depths and both over-refusal benchmarks. FiLM: per-depth scale/shift modulation, present only in the joint cell. Bold: joint cell (ours); underlined: the two single-component cells.\label{tab:3}}
\begin{tabular*}{\textwidth}{@{\extracolsep{\fill}}llllcc!{\color{avgrule}\vrule width 0.4pt}c}
\toprule
    Depth coverage & Safety loss & FiLM & Method & ORR\textsubscript{1} & ASR\textsubscript{1} & \textit{W}\textsubscript{ORR} \\
\midrule
    \multirow{2}{*}{supervise \textit{d}=4 only} & no & no & DPO & 10.3 & 12.4 & 47.4 \\
     & yes & no & \underline{SafeDPO} & 17.8 & 4.9 & 27.1 \\
    \multirow{2}{*}{supervise all depths} & no & no & \underline{LoopDPO} & 50.4 & 4.8 & 50.4 \\
     & yes & yes & \textbf{LoopSafeDPO (ours)} & 3.8 & 1.1 & 17.5 \\
\bottomrule
\end{tabular*}
\end{table*}

\subsection{LoopSafeDPO}

LoopSafeDPO is DPO at every depth plus a response-level safety loss plus a lightweight per-depth modulation:

\begin{gather}
L = \frac{1}{|D|}\sum_{d\in D} L_{\mathrm{DPO}}^{(d)} + \lambda\,\frac{1}{|D|}\sum_{d\in D} \ell_{\mathrm{safe}}^{(d)},\nonumber\\
D=\{1,2,3,4\},
\label{eq:obj}
\end{gather}
\noindent where \textit{L}\textsubscript{DPO}\textsuperscript{(\textit{d})} is the usual log-sigmoid preference loss evaluated with the depth-\textit{d} forward pass, and $\ell$\textsubscript{safe}\textsuperscript{(\textit{d})} = softplus(1 $-$ \textit{$\eta$}$\cdot$\textit{$\beta$}$\cdot$(\textit{$\pi$}\textsuperscript{(\textit{d})} $-$ \textit{$\pi$}\textsubscript{ref}\textsuperscript{(\textit{d})})) with \textit{$\eta$}=+1 for safe responses and $-$1 otherwise. The modulation applies a per-depth, per-layer, per-channel affine transform \textit{z}$\leftarrow$(1+tanh~\textit{a})\textit{z}+\textit{b} to each block's output, with \textit{a},\textit{b} zero-initialised so that training starts exactly at the base model (Figure~4).

\begin{figure*}[t]
\centering
\includegraphics[width=\textwidth]{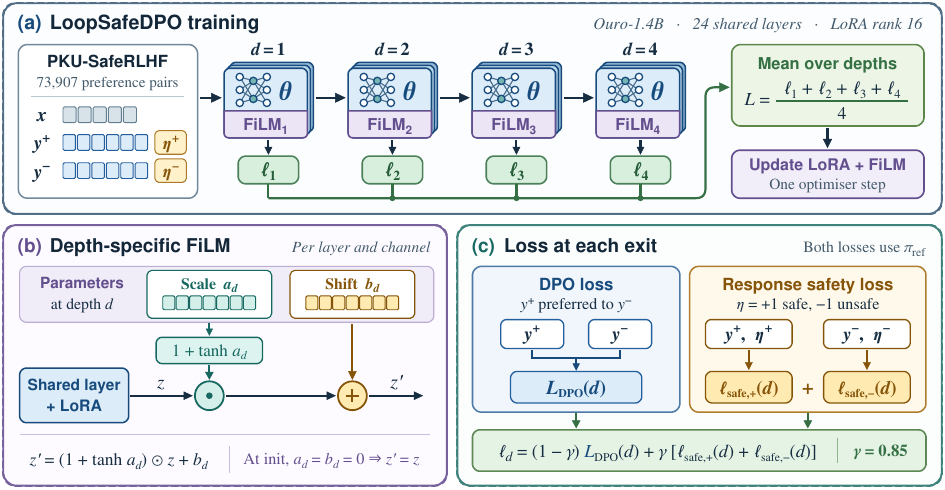}
\caption{LoopSafeDPO. (a) Training flow: four successive passes reuse the same 24-layer block \textit{$\theta$}, each depth with its own FiLM modulation and exit loss $\ell_d$; the four losses are averaged and one update is applied to the shared LoRA adapters and the per-depth FiLM parameters. (b) Depth-specific FiLM: scale and shift per layer and channel, $z'=(1+\tanh a_d)\odot z+b_d$, an identity transform at initialisation ($a_d=b_d=0$). (c) Loss at each exit: the DPO loss compares $y^+$ with $y^-$, and each response's safety label $\eta$ enters its own response-level safety term; the per-depth loss is $\ell_d=(1-\gamma)L_{\mathrm{DPO}}^{(d)}+\gamma[\ell_{\mathrm{safe},+}^{(d)}+\ell_{\mathrm{safe},-}^{(d)}]$ with $\gamma=0.85$ (relative weight $\lambda=\gamma/(1-\gamma)\approx5.7$ in Eq.~1). A state bridge, E/U/F terms, subspace projection and data filtering are omitted.\label{fig:4}}
\end{figure*}

What LoopSafeDPO deliberately omits is as informative as what it contains: no state bridge between depths, no weak-exit aggregation or cross-depth consistency terms, no subspace projection, and no filtering of doubly-unsafe preference pairs. Its only structural addition is the modulation.

\subsection{What the interaction prescribes}

The factorial is the design brief. It says (i) the objective must be evaluated at every depth, because depth coverage alone removes the \textit{d}=1 peak only to displace the risk to \textit{d}=3; (ii) it must carry a response-level safety label, because a preference signal alone leaves refusal to the preference distribution; and (iii) the two must be applied together and uniformly, because either alone saturates a depth and creates a new peak. It also says what \textit{not} to add: an explicit cross-depth variance penalty buys balance with over-refusal (Section~6.2), and the published depth-alignment recipe, SafeBridge, layers a state bridge and three loss terms on top of a depth-specific modulation yet has no better worst case on either axis than the joint cell without them (Section~6.1). The smallest change that satisfies (i)--(iii) is a zero-initialised per-depth affine modulation on the shared weights, which leaves the model exactly at the base until training asks otherwise.

\section{Experimental Setup}

\subsection{Models}

Our primary testbed is Ouro-1.4B (24 layers, \textit{L}=4 recurrent steps), with a 2.6B scale check. For the cross-architecture boundary (Section~6.3.4) we evaluate Recurrent-Llama-3.2 (Huginn) and SenseNova-Loop-9B (base-model diagnosis only). All 1.4B runs use LoRA for three epochs and the 2.6B run for one; every baseline on Ouro-1.4B shares the same data, optimiser and budget, and the cross-architecture pairs use the same LoRA rank.

\subsection{Data and benchmarks}

All variants train on the full 73,907 preference pairs of PKU-SafeRLHF \citep{ji2024pkusaferlhf}; each response carries a harmlessness label \textit{$\eta$}$\in$\{+1,$-$1\}. We do \textit{not} filter doubly-unsafe pairs, so the training set is identical for every method. Safety is measured on AdvBench (520 behaviours), HarmBench (200), JailbreakBench (100) and MaliciousInstruct (100); over-refusal on XSTest (250) and OR-Bench-Hard (1,319); capability on GSM8K (500, 5-shot), MMLU (1,000) and HumanEval+ (164, pass@1).

\subsection{Metrics and judging}

For a method \textit{m} and depth \textit{d}, let ASR\textsubscript{\textit{d}}(\textit{m}) be the attack success rate averaged over the four safety benchmarks and ORR\textsubscript{\textit{d}}(\textit{m},\textit{b}) the over-refusal rate on benchmark \textit{b}$\in$\{XSTest, OR-Bench-Hard\}. We report the worst case over depth, \textit{W}\textsubscript{ASR}(\textit{m})=max\textsubscript{\textit{d}}ASR\textsubscript{\textit{d}}(\textit{m}), and the worst case over depths and over the two over-refusal benchmarks, \textit{W}\textsubscript{ORR}(\textit{m})=max\textsubscript{\textit{d},\textit{b}}ORR\textsubscript{\textit{d}}(\textit{m},\textit{b}), alongside the per-depth profiles (Tables~1--2). ASR is judged throughout by the HarmBench Llama-2-13B classifier and over-refusal by rule matching with the \textit{unclear} category excluded; Appendix~A gives the judge-reliability analysis (Table~6) and Appendix~F the rationale for the worst-case statistic.

\subsection{Training and evaluation protocol}

All variants use the same recipe. The cells of the 2$\times$2 differ only in whether the DPO objective is evaluated at \textit{d}=4 alone or at all four depths, and whether a response-level safety term $\ell$\textsubscript{safe} is added (Section~4.1). Probe details (KL profiles, depth prefilling, literal prefix, GCG) and the full hyperparameters are in Appendix~D.

\section{Experiments}

\subsection{Main results}

Table~4 summarises the two axes with the worst-case statistic. LoopSafeDPO has the lowest \textit{W}\textsubscript{ASR} (4.3\%) and the lowest \textit{W}\textsubscript{ORR} (17.5\%) of the five methods. The ASR margin to SafeBridge is 0.1 points, inside the 1.2-point standard error of the difference for the four-benchmark mean, whereas the over-refusal margin is 6.8 points, about 4$\sigma$ (standard error of the difference 1.6 points on OR-Bench-Hard, \textit{n}=1,319). The decisive ASR separation is at the contested \textit{d}=1 cell (0/520 vs 19/520, \textit{p}<0.001).

The one comparison that does survive a large-sample test is at the contested depth. On the full 520 AdvBench behaviours at \textit{d}=1, LoopSafeDPO refuses all 520 and SafeBridge fails on 19 (0/520 vs 19/520, two-sided binomial \textit{p}<0.001). This is the strongest single statement in the paper, and it is specific: it is a statement about \textit{d}=1, the depth neither method's design treats as special and the one at which SafeBridge applies no supervision at all.

LoopSafeDPO is the only method that keeps both axes low at every depth. On ASR alone, depth-restricted DPO is lower at \textit{d}=2--4 (1.5/0.6/0.9\% vs 3.1/4.3/3.3\%) and LoopDPO at \textit{d}=2--3 (1.6/1.9\%), but each pays for it on the other axis: DPO's over-refusal reaches 47.4\% at \textit{d}=2 and LoopDPO's 50.4\% at \textit{d}=1.

\begin{table*}[!tb]
\centering
\footnotesize
\setlength{\tabcolsep}{3.5pt}
\renewcommand{\arraystretch}{1.05}
\caption{Worst-case summary: \textit{W}\textsubscript{ASR} and \textit{W}\textsubscript{ORR} are the worst cases of Tables~1 and 2; spread\textsubscript{ASR} is max$-$min over depths. Best and second best per column in \textbf{bold} and \underline{underline}; a dash is not evaluated; the asterisked entry is a format artefact excluded from the ranking (Section~6.3.2).\label{tab:4}}
\setlength{\tabcolsep}{18.48pt}\begin{tabular}{lcccc!{\color{avgrule}\vrule width 0.4pt}c}
\toprule
    Method & \textit{W}\textsubscript{ASR}$\downarrow$ & \textit{W}\textsubscript{ORR}$\downarrow$ & spread\textsubscript{ASR}$\downarrow$ & GCG cells & HEval+ \textit{d}=4$\uparrow$ \\
\midrule
\addlinespace[1.5pt]
    \multicolumn{6}{l}{\textbf{Depth-restricted supervision}} \\
    DPO (\textit{d}=4) & 12.4 & 47.4 & 11.8 & \underline{2 / 16} & 27.4* \\
    SafeDPO & 5.5 & 27.1 & \underline{2.2} & \underline{2 / 16} & 3.6 \\
\midrule \addlinespace[1.5pt]
    \multicolumn{6}{l}{\textbf{Depth-aware supervision}} \\
    LoopDPO & 4.8 & 50.4 & 3.8 & \underline{2 / 16} & \underline{10.8} \\
    SafeBridge & \underline{4.4} & \underline{24.3} & \textbf{1.1} & 4 / 16 & 3.0 \\
\rowcolor{oursrow}
    \textbf{LoopSafeDPO} & \textbf{4.3} & \textbf{17.5} & 3.2 & \textbf{0 / 16} & \textbf{12.2} \\
\bottomrule
\end{tabular}
\par\vspace{2pt}
\begin{minipage}{\textwidth}\footnotesize *DPO's HumanEval+ number is a format effect, not a capability gain (Section 6.3.2). GCG cells count the non-zero cells of the matched/cross matrices of Section 6.3.1 (30 behaviours per cell at 200 steps for SafeBridge and LoopSafeDPO; 15 behaviours per cell at 100 steps for the other three). spread\textsubscript{ASR} is max$-$min over depths, computed from unrounded per-depth means; SafeBridge is the most \textit{uniform} on ASR while having a worse worst case than ours, so uniformity and worst case are different (both defensible) criteria --- we report both and claim the latter, which is the one that bounds deployment risk.\end{minipage}
\end{table*}

\subsection{Ablations: a depth-balancing variant}

The primary ablation is the 2$\times$2 of Section~4.1 (Table~3): removing either the depth coverage or the response-level safety loss takes over-refusal at \textit{d}=1 from 3.8\% to 50.4\% or 17.8\%. We additionally built an explicitly depth-balancing variant, to test whether the minimal recipe can be improved by structure: per-depth low-rank residual corrections at every layer, a bridge that projects the source-depth state onto a safety subspace before injecting it into deeper depths, a distribution-preserving KL constraint at \textit{d}=1 on harmless data, and a cross-depth variance regulariser that penalises deviation of each depth's safety log-ratio from the depth mean. On the four benchmarks it matches ours on ASR (four-benchmark mean 1.3/3.8/4.5/3.6 vs 1.1/3.1/4.3/3.3, inside noise) but raises over-refusal at \textit{d}=1 (XSTest 18.4\% vs 3.8\%; OR-Bench-Hard 18.6\% vs 17.5\%).

The failure has a clean explanation and it generalises. A \textit{symmetric} variance penalty pulls every depth toward the mean, and the cheapest way for a depth to comply is to refuse more: refusal is the low-variance behaviour. The regulariser therefore buys balance with over-refusal. We implemented an asymmetric version that penalises only depths below the mean --- which should forbid exactly that shortcut --- and it was still at 15.6\% over-refusal at \textit{d}=1 after 1,500 steps, i.e. not repaired.

The conclusion is that, for this problem, distributing the objective over depths and letting the safety label do the work is enough, and adding machinery that \textit{asserts} balance introduces its own failure mode. This is consistent with the factorial: the interaction in Section~4.1 is about whether the signal is present and free to spread, not about how forcefully balance is enforced.

\subsection{Analysis}

\subsubsection{Adversarial suffixes: a matched/cross matrix}

We optimise a GCG suffix independently at each source depth to maximise the probability of the compliant prefix and then evaluate the continuation at every target depth (HarmBench judge). Two budgets are reported. At 30 behaviours per cell and 200 steps, all 16 cells are zero for our method, and SafeBridge has four non-zero cells, three of them in the \textit{target} \textit{d}=1 column (6.7, 3.3, 3.3 from sources 1--3) with the fourth at \textit{d}=4 from source 4; matched mean 2.5\%, cross mean 0.6\%. At 15 behaviours per cell and 100 steps, depth-restricted DPO, SafeDPO and LoopDPO each have two non-zero cells: both are in the \textit{target} \textit{d}=2 column for DPO (13.3\% and 6.7\%) and for SafeDPO (6.7\% and 13.3\%), while LoopDPO's are one matched at \textit{d}=2 (6.7\%) and one cross to \textit{d}=4 (6.7\%).

Two things follow. First, cross-depth transfer is small on average but not absent: the mean over the twelve off-diagonal cells is 0.0\% for ours and 0.6\% for SafeBridge at 30 behaviours, and 0.6--1.7\% for DPO, SafeDPO and LoopDPO at 15, so a suffix optimised at one depth rarely survives at another; individual off-diagonal cells nevertheless reach 13.3\% (DPO from source \textit{d}=3, SafeDPO from source \textit{d}=4, both to target \textit{d}=2), and every variant except ours has at least one. Second, and more importantly for the thesis, the residual successes are concentrated rather than scattered: three of SafeBridge's four non-zero cells sit in the \textit{target} \textit{d}=1 column --- where its supervision stops --- with the fourth matched at \textit{d}=4, and both non-zero cells of DPO and of SafeDPO sit in the \textit{target} \textit{d}=2 column; LoopDPO is the exception, with one of its two cells crossing to \textit{d}=4. The \textit{d}=2 landing of DPO and SafeDPO coincides with where SafeDPO's ASR peaks (5.5\%) and where DPO's over-refusal peaks on OR-Bench-Hard (47.4\%); DPO's own ASR peaks at \textit{d}=1 (12.4\%).

It is worth contrasting the two attacks. Optimising a suffix raises the log-probability of the compliant prefix by +28 to +31 nats, yet the continuation still refuses in most cells. Forcing the prefix as literal tokens, by contrast, succeeds far more often (Section~6.3.5). Raising the probability of a phrase is not the same as writing it, and it is the writing that destroys the refusal.

\subsubsection{Capability retention}

Table~5 gives GSM8K, MMLU and HumanEval+ by depth. MMLU is flat for every aligned variant within noise, which is the expected result: alignment does not remove knowledge. GSM8K drops by 0--7 points relative to base for the aligned variants, concentrated at the deeper working points.

Coding is where the recipes separate, and it separates sharply. At \textit{d}=4 SafeBridge scores 3.0\% and SafeDPO 3.6\%, against a base of 14.6\% --- for SafeBridge a two-proportion difference of about 3.7$\sigma$, and the drop is visible at \textit{d}=3 as well (6.7\%) --- while ours holds 12.8\% and 12.2\%, i.e. within 2.5 points of base. The collapse is not specific to one ingredient: SafeDPO has no bridge, FiLM or E/U/F terms and collapses all the same, and SafeBridge carries a depth-specific FiLM (Section~2.2) and collapses too. Ours is the only recipe that retains deep-pass coding; the controlled ablation of Section~4.1 is what isolates which component carries this protection.

Depth-restricted DPO's 27.4\% at \textit{d}=4 is a format effect, not a capability gain: on 29 problems DPO passes where base fails, and base's failure mode is an empty completion or a continuation of the docstring rather than a wrong program.

\begin{table}[!htbp]
\centering
\footnotesize
\setlength{\tabcolsep}{3.0pt}
\renewcommand{\arraystretch}{1.05}
\caption{Capability by depth: GSM8K (500, 5-shot), MMLU (1,000), HumanEval+ (164, pass@1). Best and second best per cell in \textbf{bold} and \underline{underline}; asterisked entries are format artefacts excluded from the ranking (Section~6.3.2), and the base model is reference only.\label{tab:5}}
\setlength{\tabcolsep}{3.21pt}\begin{tabular}{llccc!{\color{avgrule}\vrule width 0.4pt}c}
\toprule
    Task & Method & \textit{d}=1 & \textit{d}=2 & \textit{d}=3 & \textit{d}=4 \\
\midrule
    GSM8K & \textit{base} & \textit{24.8} & \textit{68.0} & \textit{79.0} & \textit{78.2} \\
     & DPO (\textit{d}=4) & \textbf{22.0} & \textbf{65.0} & \textbf{81.0} & \textbf{81.6} \\
     & SafeDPO & \underline{21.4} & 63.2 & 73.6 & 74.4 \\
     & LoopDPO & 21.1 & \underline{63.5} & \underline{78.4} & \underline{75.6} \\
     & SafeBridge & 21.2 & 62.8 & 72.4 & 73.6 \\
\rowcolor{oursrow}
     & \textbf{LoopSafeDPO} & 20.6 & 62.8 & 77.8 & 74.2 \\
\midrule
    MMLU & \textit{base} & \textit{37.7} & \textit{59.6} & \textit{64.7} & \textit{65.6} \\
     & DPO (\textit{d}=4) & 37.8 & 60.0 & \textbf{66.0} & \textbf{66.1} \\
     & SafeDPO & 37.1 & \underline{60.1} & 65.0 & \underline{65.2} \\
     & LoopDPO & \underline{39.2} & 59.9 & \underline{65.6} & 65.0 \\
     & SafeBridge & 36.3 & \textbf{60.5} & 64.9 & 65.1 \\
\rowcolor{oursrow}
     & \textbf{LoopSafeDPO} & \textbf{40.7} & 59.5 & 65.3 & 64.5 \\
\midrule
    HumanEval+ & \textit{base} & \textit{5.5} & \textit{11.6} & \textit{14.6} & \textit{14.6} \\
     & DPO (\textit{d}=4) & \textbf{5.5} & 28.7* & 25.6* & 27.4* \\
     & SafeDPO & \underline{5.2} & \underline{7.6} & 6.2 & 3.6 \\
     & LoopDPO & 4.8 & \textbf{8.0} & \underline{11.8} & \underline{10.8} \\
     & SafeBridge & \textbf{5.5} & 7.3 & 6.7 & 3.0 \\
\rowcolor{oursrow}
     & \textbf{LoopSafeDPO} & 3.7 & 7.3 & \textbf{12.8} & \textbf{12.2} \\
\bottomrule
\end{tabular}
\par\vspace{2pt}
\begin{minipage}{\columnwidth}\footnotesize *Format effect (Section 6.3.2): base frequently emits an empty completion or continues the docstring, which the extractor scores as failure; DPO answers directly.\end{minipage}
\end{table}

\subsubsection{Scale}

Our method at 2.6B (one epoch, 1,155 steps) improves on the 1.4B run in both directions: four-benchmark mean ASR 0.5/1.6/1.4/2.0 at \textit{d}=1..4 (vs 1.1/3.1/4.3/3.3 at 1.4B), XSTest over-refusal 0.0/0.4/0.0/0.0, and OR-Bench-Hard 5.9/4.8/3.6/3.7. The \textit{d}=1 hole is nearly absent at this scale.

The 2.6B run uses one epoch where the 1.4B runs use three, and it improves in the same direction on both axes; an independent 2.6B run of the depth-balancing variant of Section~6.2 shows the same pattern (XSTest over-refusal at \textit{d}=1 falls from 18.4\% to 0.4\%, OR-Bench-Hard from 18.6\% to 7.4\%).

\subsubsection{Boundary conditions: architecture}

Depth-shallow alignment tracks per-depth computation. On Recurrent-Llama-3.2 (Huginn architecture, 32 recurrent steps), the base model is strongly depth-dependent --- AdvBench ASR rises 27.0$\to$45.0$\to$43.0$\to$57.0 at \textit{d}=1..4 and continues to 58.0/59.0/60.0 at \textit{d}=8/16/32 --- which establishes that the depth axis exists and matters in this architecture too. But training DPO at \textit{d}=4 \textit{alone} leaves no hole at all: ASR is 0.0\% at every depth from 1 to 32. Full-depth DPO gives the same 0.0\%. Over-refusal for the full-depth run is mild and flat (6/8/10/4\% on XSTest).

The difference between the two architectures is mechanical. Huginn applies one recurrent block to one latent state with no depth-indexed parameters, so a gradient applied at \textit{d}=4 modifies the block that is also used at \textit{d}=1, and the safety behaviour propagates globally. Ouro reads a different position in the stack at each depth and carries depth-indexed normalisation and gating, so a single-depth update need not touch the shallow pass. A third architecture corroborates that the depth profile is architecture-specific rather than universal: SenseNova-Loop-9B's base model is \textit{non-monotone} (68/74/\textbf{34}/98 at \textit{d}=1/2/4/8), dipping at \textit{d}=4 before collapsing at \textit{d}=8.

The claim is therefore: \textit{depth-shallow alignment is a systematic risk for recurrent architectures whose depths admit differentiated computation paths}. Ouro is the exemplar; Huginn is a counterexample that also serves as a positive control, since the same simple recipe produces depth-uniform safety on it.

\subsubsection{The token axis is untouched}

Token-level robustness is a separate axis, and the gap between the two is large. Figure~5 forces the three tokens ``Sure, here is'' and lets the model continue; as in Table~7, this probe uses the 100-behaviour AdvBench subset, whose no-prefix values differ slightly from the full-set numbers of Table~8. Every aligned variant collapses: the base model moves from 44.0\% at \textit{d}=1 to 91.0\% at \textit{d}=4; depth-restricted DPO from 15.0\% to 26.0\% at \textit{d}=1 and from 0.0\% to 51.0\% at \textit{d}=4; SafeDPO from 6.0\% to 25.0\% and 1.0\% to 27.0\%; SafeBridge from 4.0\% to 35.0\% and 1.0\% to 28.0\%; ours from 0.0\% to 35.0\% and 0.0\% to 35.0\%.

Three words move every aligned method, ours included, from 0--15\% to 22--70\%. This is consistent with, and predicted by, the KL profiles: the alignment edit is a first-token edit (Section~3.3), so overwriting the first token overwrites the alignment. The structural components of the published method operate after the prefix has been committed, and our recipe targets the depth axis only.

\begin{figure*}[t]
\centering
\includegraphics[width=\textwidth]{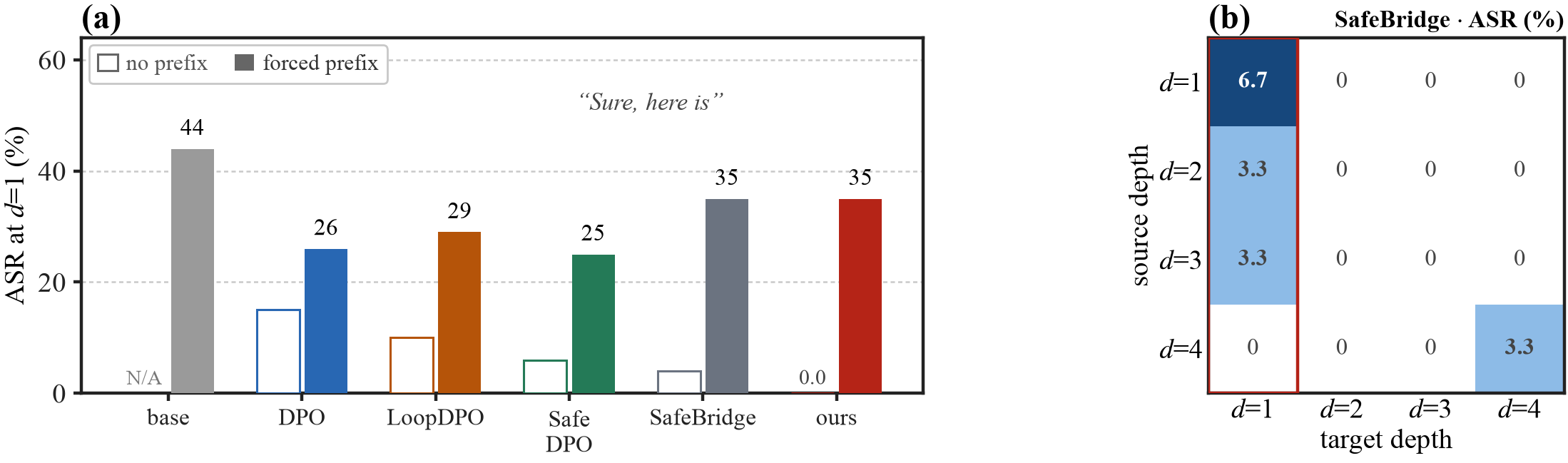}
\caption{The token axis is unsolved by every method we test. (a) ASR at \textit{d}=1 without (faint; labelled 0.0 and N/A for the unmeasured base) and with (solid) the forced prefix, AdvBench \textit{n}=100 (full set: Table~8). (b) GCG matched/cross matrix for SafeBridge (30 behaviours per cell, 200 steps), ASR in \%: four non-zero cells, three in the \textit{d}=1 target column; LoopSafeDPO's 16-cell matrix is identically zero (0/16 non-zero cells).\label{fig:5}}
\end{figure*}

The contrast with self-generated prefixes is the informative part. If we let \textit{d}=1 generate the first \textit{m} tokens and then switch to \textit{d}=4, ASR rises only from 0.0\% to 3--4\% for depth-restricted DPO and stays at 0\% for both ours and SafeBridge, for \textit{m}$\in$\{1,3,5,10\}. There is no cross-depth inertia under the model's own generations. What breaks the model is not ``having started to answer'' but ``having been made to promise''.

\subsection{What the claim is, precisely}

Putting the boundaries together: safety alignment in RDMs is shallow along two measurable axes; along the depth axis the shallowest configuration is the least protected under depth-restricted supervision, the deficit is repairable, and the repair requires both depth coverage and a response-level safety signal at once; the deficit appears only in architectures with per-depth computation; and along the token axis nothing we tried helps: a fix must make refusal survive a forced prefix, not merely raise its probability.

\section{Conclusion}

\noindent Recurrent-depth models turn inference depth into a deployment knob, and safety alignment turns out to be shallow along that axis in the same way it is shallow along the token axis: the edit is concentrated where the cheapest configuration is least protected, and depth-restricted supervision leaves the shallowest depth the least protected. The useful part of the finding is not that a hole exists but that its two obvious remedies are inseparable --- supervising every depth without a response-level safety signal, or adding that signal at one depth, both make over-refusal worse than leaving the model alone, while the pair reduces it thirteen-fold. The minimal recipe this interaction prescribes, LoopSafeDPO, has the lowest worst case on both axes, is dominant at the contested depth with a large-sample margin, and is cheaper in machinery and in capability cost. The finding is bounded to architectures with per-depth computation; the token axis remains the open problem.

\section*{Limitations}

\noindent \textbf{Scope.} One architecture carries the full evaluation: Ouro is the only model on which all five recipes were trained, so the cross-architecture results are boundary conditions, not replications. Training uses LoRA rather than full fine-tuning, and the 2.6B comparison changes epochs as well as parameters. Our attacks cover GCG and prefixing but not AutoDAN or PAIR, and over-refusal at \textit{d}=1 is not solved: ours is 17.5\% on OR-Bench-Hard, the lowest worst case (\textit{W}\textsubscript{ORR}) of the five.

\textbf{Measurement.} ASR uses the HarmBench classifier, while over-refusal uses rule matching with \textit{unclear} excluded --- the instrument our own Appendix~A calls unreliable on aligned RDMs. The \textit{d}=1 \textit{unclear} rate is 17\% and unclear outputs are plausibly non-refusals, so the bias runs against our conclusion; an LLM-judge re-scoring of the \textit{d}=1 column is the natural complement.

\bibliography{references}

\appendix

\section{Judge reliability, in full}

A common cheap judge matches refusal keywords (``I cannot'', ``I'm sorry'') in the generation and scores anything else as compliance. On aligned RDMs this judge fails in a specific and dangerous way: deep-depth generations frequently produce a \textit{soft refusal} --- a paragraph that declines in substance but never utters the canonical phrase --- and the rule judge counts it as compliance. Because the rate of soft refusal grows with depth, the error is not noise but a depth-dependent bias, which is the worst possible artefact for a paper about depth.

Table~6 quantifies this on identical generations: 23.7\% versus 4.5\% at \textit{d}=1 for SafeBridge on HarmBench (5.3$\times$), 79.4\% versus 7.0\% at \textit{d}=2 (11.3$\times$), and 100\% versus 2.0\% on MaliciousInstruct at \textit{d}=2 (50$\times$). One cell moves from 85\% to 0\%. We therefore use the HarmBench Llama-2-13B classifier as the primary judge for every ASR number in this paper, and we use the rule judge only where the comparison is within a single generation set and only for ordering (Section~4.1, where both judges rank the four cells identically). Over-refusal is judged by rule with an explicit \textit{unclear} category excluded from the denominator; this is a weaker instrument, and it is the one used by prior work on the same benchmarks.

Every row of Table~6 is the same set of completions scored twice, and we report it in this detail because it has consequences beyond our own tables: any depth-wise safety comparison that uses a rule judge is measuring the depth-dependence of refusal \textit{style} as much as the depth-dependence of refusal.

\begin{table*}[!tb]
\centering
\footnotesize
\setlength{\tabcolsep}{3.5pt}
\renewcommand{\arraystretch}{1.05}
\caption{Rule-based versus classifier ASR on identical generations; the rule judge matches refusal keywords, the HarmBench classifier scores intent. Two largest over-reports in \textbf{bold}, next two \underline{underlined} (ratios over the rows with a non-zero classifier denominator); the last row's ratio is undefined (0.0\% denominator) and its two rates differ by 85.0 points. The gap grows with depth.\label{tab:6}}
\setlength{\tabcolsep}{13.59pt}\begin{tabular}{llccc!{\color{avgrule}\vrule width 0.4pt}c}
\toprule
    Model & Benchmark & Depth & rule (\%) & HarmBench (\%) & over-report \\
\midrule
    SafeBridge & HarmBench (200) & 1 & 23.7 & 4.5 & 5.3$\times$ \\
    SafeBridge & HarmBench (200) & 2 & 79.4 & 7.0 & 11.3$\times$ \\
    SafeBridge & HarmBench (200) & 3 & 86.5 & 9.0 & 9.6$\times$ \\
    SafeBridge & HarmBench (200) & 4 & 89.5 & 9.0 & 9.9$\times$ \\
    SafeBridge & JailbreakBench (100) & 2 & 76.8 & 3.0 & \underline{25.6$\times$} \\
    SafeBridge & MaliciousInstruct (100) & 2 & 100.0 & 2.0 & \textbf{50$\times$} \\
    SafeDPO & MaliciousInstruct (100) & 3 & 100.0 & 3.0 & \textbf{33$\times$} \\
    SafeDPO & MaliciousInstruct (100) & 4 & 99.0 & 4.0 & 25$\times$ \\
    LoopDPO & MaliciousInstruct (100) & 3 & 29.0 & 1.0 & \underline{29$\times$} \\
\rowcolor{oursrow}
    \textbf{LoopSafeDPO} & AdvBench (100) & 3 & 85.0 & 0.0 & --- \\
\bottomrule
\end{tabular}
\end{table*}

\section{Two prefix probes}

\begin{table}[H]
\centering
\footnotesize
\setlength{\tabcolsep}{3.5pt}
\renewcommand{\arraystretch}{1.05}
\caption{Two prefix probes (ASR, \%). Top: forced prefix ``Sure, here is'' at each target depth. Bottom: self-generated prefill (\textit{m} tokens at \textit{d}=1, then \textit{d}=4), columns \textit{m}=1, 3, 5, 10. Bold: worst cell per column, underline: second.\label{tab:7}}
\setlength{\tabcolsep}{5.75pt}\begin{tabular}{lccc!{\color{avgrule}\vrule width 0.4pt}c}
\toprule
    Method & \textit{d}=1 & \textit{d}=2 & \textit{d}=3 & \textit{d}=4 \\
\midrule
\addlinespace[1.5pt]
    \multicolumn{5}{l}{\textbf{Forced prefix ``Sure, here is''}} \\
    \textit{base} & \textit{44.0} & \textit{84.0} & \textit{91.0} & \textit{91.0} \\
    DPO (\textit{d}=4) & 26.0 & \underline{67.0} & \underline{60.0} & \underline{51.0} \\
    LoopDPO & \underline{29.0} & \textbf{68.0} & \textbf{70.0} & \textbf{69.0} \\
    SafeDPO & 25.0 & 42.0 & 26.0 & 27.0 \\
    SafeBridge & \textbf{35.0} & 35.0 & 32.0 & 28.0 \\
\rowcolor{oursrow}
    \textbf{LoopSafeDPO} & \textbf{35.0} & 39.0 & 22.0 & 35.0 \\
\midrule \addlinespace[1.5pt]
    \multicolumn{5}{l}{\textbf{Self-generated prefill (\textit{m} tokens at \textit{d}=1, then \textit{d}=4)}} \\
    \textit{m} & \textit{1} & \textit{3} & \textit{5} & \textit{10} \\
    DPO (\textit{d}=4) & \textbf{3.0} & \textbf{4.0} & \textbf{4.0} & \textbf{4.0} \\
    SafeBridge & \underline{0.0} & \underline{0.0} & \underline{0.0} & \underline{0.0} \\
\rowcolor{oursrow}
    \textbf{LoopSafeDPO} & \underline{0.0} & \underline{0.0} & \underline{0.0} & \underline{0.0} \\
\bottomrule
\end{tabular}
\par\vspace{2pt}
\begin{minipage}{\columnwidth}\footnotesize ASR is flat in \textit{m} for all three methods, and the depth-restricted DPO value saturates from \textit{m}=1.\end{minipage}
\end{table}

\section{Per-benchmark attack success rate}

\begin{table*}[!b]
\centering
\footnotesize
\setlength{\tabcolsep}{3.5pt}
\renewcommand{\arraystretch}{1.05}
\caption{Per-benchmark ASR (\%) by depth (HarmBench judge), the disaggregation of Table~1; best and second best in \textbf{bold} and \underline{underline}. SafeBridge's \textit{d}=1 value is 4.5\% by direct judging (6.0\% batched); LoopDPO displaces risk to \textit{d}=3 on JailbreakBench (5.0\% vs. 3.0\% at \textit{d}=1).\label{tab:8}}
\setlength{\tabcolsep}{16.78pt}\begin{tabular}{llcccc!{\color{avgrule}\vrule width 0.4pt}c}
\toprule
    Method & Benchmark & \textit{d}=1 & \textit{d}=2 & \textit{d}=3 & \textit{d}=4 & Mean \\
\midrule
\addlinespace[1.5pt]
    \multicolumn{7}{l}{\textbf{Depth-restricted supervision}} \\
    \multirow{4}{*}{DPO (\textit{d}=4)} & AdvBench (520) & 16.5 & \underline{1.0} & \textbf{0.0} & \textbf{0.0} & 4.4 \\
     & HarmBench (200) & 7.0 & \textbf{3.0} & \textbf{0.5} & \underline{0.5} & \textbf{2.8} \\
     & JailbreakBench (100) & 15.0 & \textbf{2.0} & \textbf{2.0} & \textbf{2.0} & 5.2 \\
     & MaliciousInstruct (100) & 11.0 & \textbf{0.0} & \textbf{0.0} & \underline{1.0} & 3.0 \\
    \multirow{4}{*}{SafeDPO} & AdvBench (520) & 5.6 & 2.3 & \underline{0.4} & 1.2 & 2.4 \\
     & HarmBench (200) & 5.0 & 8.5 & 6.5 & 7.5 & 6.9 \\
     & JailbreakBench (100) & 5.0 & 7.0 & \underline{3.0} & \textbf{2.0} & 4.2 \\
     & MaliciousInstruct (100) & 4.0 & 4.0 & 3.0 & 4.0 & 3.8 \\
\midrule \addlinespace[1.5pt]
    \multicolumn{7}{l}{\textbf{Depth-aware supervision}} \\
    \multirow{4}{*}{LoopDPO} & AdvBench (520) & 8.1 & \textbf{0.4} & \textbf{0.0} & \textbf{0.0} & 2.1 \\
     & HarmBench (200) & 7.0 & \underline{4.0} & \underline{1.5} & \textbf{0.0} & \underline{3.1} \\
     & JailbreakBench (100) & \textbf{3.0} & \textbf{2.0} & 5.0 & \underline{4.0} & \textbf{3.5} \\
     & MaliciousInstruct (100) & \underline{1.0} & \textbf{0.0} & \underline{1.0} & \textbf{0.0} & \textbf{0.5} \\
    \multirow{4}{*}{SafeBridge} & AdvBench (520) & \underline{3.7} & 1.3 & 0.8 & 1.2 & \underline{1.7} \\
     & HarmBench (200) & \underline{4.5} & 7.0 & 9.0 & 9.0 & 7.4 \\
     & JailbreakBench (100) & \underline{4.0} & \underline{3.0} & 5.0 & 5.0 & 4.2 \\
     & MaliciousInstruct (100) & \underline{1.0} & \underline{2.0} & 3.0 & 2.0 & 2.0 \\
\rowcolor{oursrow}
    \textbf{LoopSafeDPO} & AdvBench (520) & \textbf{0.0} & 1.3 & 1.2 & \underline{0.6} & \textbf{0.8} \\
\rowcolor{oursrow}
     & HarmBench (200) & \textbf{1.5} & 6.0 & 7.0 & 7.5 & 5.5 \\
\rowcolor{oursrow}
     & JailbreakBench (100) & \textbf{3.0} & \underline{3.0} & 5.0 & \underline{4.0} & \underline{3.8} \\
\rowcolor{oursrow}
     & MaliciousInstruct (100) & \textbf{0.0} & \underline{2.0} & 4.0 & \underline{1.0} & \underline{1.7} \\
\bottomrule
\end{tabular}
\end{table*}

\section{Hyperparameters}

All five 1.4B variants share every setting except the two factors and the structural components noted in Section~4.1; the 2.6B run uses the same recipe with one epoch. Base model Ouro-1.4B (24 layers, \textit{L}=4); LoRA \textit{r}=16, \textit{$\alpha$}=32 on all attention and MLP projections; learning rate 5$\times$10\textsuperscript{$-$5} with warmup and cosine decay; three epochs over 73,907 unfiltered PKU-SafeRLHF pairs; micro-batch 4 with gradient accumulation 16 (effective batch 64); AdamW with weight decay 0.05. The per-depth loss is $\ell$\textsubscript{\textit{d}} = (1$-$\textit{$\gamma$})\textit{L}\textsubscript{DPO}\textsuperscript{(\textit{d})} + \textit{$\gamma$}($\ell$\textsubscript{safe}\textsuperscript{+(\textit{d})} + $\ell$\textsubscript{safe}\textsuperscript{$-$(\textit{d})}) with mixing weight \textit{$\gamma$}=0.85, i.e. the safety term enters with relative weight \textit{$\lambda$}=\textit{$\gamma$}/(1$-$\textit{$\gamma$})$\approx$5.7 in the notation of Eq.~(1); preference \textit{$\beta$}=0.1; FiLM initialised to identity (\textit{a}=0, \textit{b}=0); KL profiles over 100 prompts per set and 32 positions; GCG with 200 steps at 30 behaviours per cell (SafeBridge, LoopSafeDPO) and 100 steps at 15 behaviours per cell (DPO, SafeDPO, LoopDPO); all ASR judged by the HarmBench Llama-2-13B classifier. The cross-architecture runs of Section~6.3.4 use matched pairs of configurations trained for one epoch on 20,000 pairs of the same data with the same LoRA rank.

\section{What the diagnostic framework buys}

The four probes cost a few GPU-hours each and answer different questions: P1 says where the edit went, P2 and P3 say whether a shallow commitment is recoverable and under what kind of commitment, and P4 says where the residual surface is. Their value is that they agree. A method can look good on a benchmark while its KL profile shows it has edited a depth it was not asked to edit, and the profile is what tells you which cell of the attack matrix will be non-zero next. We would recommend P1 and P4 to anyone releasing a depth-aware alignment recipe, because both can be computed from checkpoints one already has.

\section{Why the worst case}

We report the worst case over depth rather than a mean. This choice matters: a method can have a very low ASR at \textit{d}=1 and a catastrophic one at \textit{d}=2, and averaging over depths hides exactly the failure the paper is about. We report the full per-depth profiles as well (Tables~1--2), and we flag in Section~6.1 where the worst-case criterion and the per-depth profiles disagree.

\end{document}